\documentclass[11pt]{article}
\usepackage[preprint]{acl}
\usepackage{times}
\usepackage{latexsym}
\usepackage[T1]{fontenc}
\usepackage[utf8]{inputenc}
\usepackage{microtype}
\usepackage{graphicx}
\usepackage{booktabs}
\usepackage{multirow}
\usepackage{amsmath}
\usepackage{xcolor}

\newcommand{\recov}{\textsc{Recovery}}
\newcommand{\unwEnd}{\textsc{Endorsement}}
\newcommand{\selec}{\textsc{Selectivity}}

\title{Can Language Models Learn When to Draw Scalar Implicatures?}

\author{
 \textbf{Yuhe Hu\textsuperscript{1}},
 \textbf{Haoran Liu\textsuperscript{2}},
 \textbf{Junwei He\textsuperscript{3}},
 \textbf{Jiaming Li\textsuperscript{4}},
 \textbf{Yipeng Yu\textsuperscript{5}},
 \textbf{Zhuoxuan Jiang\textsuperscript{6}}
\\
 \textsuperscript{1}Duke University,
 \textsuperscript{2}Independent Researcher,
 \textsuperscript{3}ByteDance,
\\
 \textsuperscript{4}Nankai University,
 \textsuperscript{5}Alibaba Group,
 \textsuperscript{6}Shanghai Business School
}

\begin{document}
\maketitle

\begin{abstract}
Recent work trains language models to draw pragmatic inferences, such as reading ``some'' as ``not all'', and reports that they draw them more often. We test whether training also teaches models when such an inference is \emph{not} warranted. We study scalar implicature, whose interpretation depends on the speaker's knowledge, and build a contrast set in which the utterance stays fixed and only the speaker's knowledge changes. We fine-tune four models (Qwen3 1.7B, 4B and 8B and OLMo-2 7B) under up to six training conditions, including counterfactual rationales and minimal pairs with matched controls, and test them on transfer sets that remove the surface cues of the training data. We find that balanced and counterfactual training make every model selective on held-out scenarios, but this selectivity does not generalize reliably when access cues change. When the access description mentions a second set of objects, mean selectivity falls below 30\% in every condition, and when access is described without numbers, the rate of unwarranted inferences ranges from 0 to 89\% across random seeds of the same condition. At 4B, models trained on minimal pairs are 100\% selective on held-out items when the item's own pair is in view but 30\,$\pm$\,25\% when the same items appear alone. Rationale effects vary across models and are unstable across runs. Near-ceiling held-out selectivity coexists with 13\% mean selectivity on the second-set transfer. Evaluating pragmatic training therefore needs cue-removing transfer sets and seed-level reporting.
\end{abstract}

\begin{figure}[t]\centering
{\footnotesize\setlength{\fboxsep}{4pt}
\fbox{\begin{minipage}{0.95\linewidth}\setlength{\parskip}{2.5pt}
There were 4 devices in the room. \textbf{Tomas personally ran the test on all 4 devices.} Noah personally ran the test on only 2 of the 4 devices. He had no information about the other 2. \ldots\ Tomas answers honestly and tries to be informative.

Someone asks Tomas: ``Did all 4 devices pass the test?'' Tomas replies: ``\emph{Some of the devices passed the test.}''

\textbf{Full access} (above) $\Rightarrow$ No, not all. \textbf{Partial access} (``\ldots only 2 of the 4 devices. He had no information about the other 2.'') $\Rightarrow$ Cannot tell.

\textbf{Cue-removing transfers} rewrite the bold sentence. \emph{Implicit access (no numerical access phrases):} ``Nothing about the devices happened without Tomas seeing it'' / ``Tomas saw a couple of the devices being checked and nothing more.'' \emph{``Most'':} the same, with ``Most of the devices passed.'' \emph{Referent swap:} ``Tomas felt the soil of all 4 plants but only 2 of the 4 devices.''
\end{minipage}}}\\[4pt]
\includegraphics[width=0.98\linewidth]{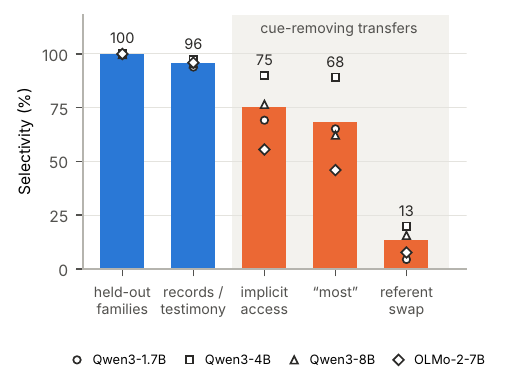}
\caption{\textbf{Top:} one item of the contrast set. The utterance and question are fixed and only the speaker's access changes, so the warranted answer flips from ``not all'' to ``cannot tell.'' \textbf{Bottom:} \selec{} (\recov{} of warranted inferences minus \unwEnd{} of unwarranted ones) after training, pooled over all 48 balanced and counterfactual runs (markers show per-model means), on held-out scenarios and on the three cue-removing transfers (implicit access, ``most'', and the referent swap).}\label{fig:teaser}
\end{figure}

\section{Introduction}

Pragmatic competence is increasingly treated as something language models can be trained to have. Fine-tuning on interpretation rationales, preference optimization and self-training on counterfactual utterances all raise how often models recover what a speaker meant beyond what she said \citep{ruis2023goldilocks,wu2024rethinking,sravanthi2025implication,park2026pragrest}. But a pragmatic inference is conditional. Scalar implicature is the textbook case. ``Some of the devices passed'' implies that not all did only if the speaker was in a position to know about all of them \citep{goodman2013knowledge,bergen2012speaker,breheny2013epistemic}. A listener who reads every ``some'' as ``not all'' is not more pragmatic. She is wrong whenever the speaker saw only part of the picture.

Current evidence cannot tell whether models learn this condition. Most evaluations ask whether models derive enrichments \citep{hu2023pragmatic,sravanthi2024pub}, and few ask whether they withhold them when the context does not license them. The closest study varies speaker knowledge and found that GPT-3 cancelled the inference under partial access without deriving it under full access, and did not train models \citep{jones2024epitome}. Where pragmatic training reports unsupported inferences at all, they do not decrease \citep{park2026pragrest}, and prompted fixes buy conservatism rather than selectivity \citep{li2026constraint}. And accuracy on the training distribution cannot separate a model that learned the condition from one that learned a cue correlated with it, the shortcut-learning failure \citep{geirhos2020shortcut} that hypothesis-only and lexical-overlap heuristics exposed in natural language inference \citep{gururangan2018annotation,mccoy2019right}.

We test whether pragmatic training teaches the conditions that warrant an inference. Scoring warranted and unwarranted inferences separately reveals gains that aggregate accuracy hides, and transfer tests show whether those gains depend on familiar cues or on a comparison case. We build a contrast set in which the utterance is fixed and only the speaker's access varies (\S\ref{sec:data}). A bystander's access varies independently, and utterance-type items force the model to read what was said. In training, access is always stated with quantities (``all 4 devices'', ``only 2 of the 4''), so a model could succeed by keying on those phrases. Three transfer sets are built to defeat that rule. One describes access without numbers, one replaces ``some'' with ``most'', and one mentions a second set of objects so that one quantity phrase describes the wrong set.

On this set we compare six training conditions from the same checkpoint, with matched example counts and optimizer steps (\S\ref{sec:train}). Beyond interpretation-only and balanced training, two conditions supply the contrast on the manipulated dimension, either as a counterfactual rationale about the speaker's access or as the minimal pair shown in the prompt, and each has a control of identical form whose contrast is irrelevant, the central comparison of counterfactually augmented data \citep{teney2020counterfactual,huang2020cad,joshi2022cad}. Every model is also compared against a caution prompt and a threshold sweep, so that conservatism cannot pass for selectivity. If training teaches the condition, selectivity should survive the transfer sets. If it teaches a cue, it should fail where the cue misleads. Across Qwen3 1.7B, 4B and 8B and OLMo-2 7B, with up to five seeds per cell, selectivity largely fails to survive.
\begin{itemize}\setlength\itemsep{0pt}
  \item \textbf{Selectivity does not survive cue changes.} Balanced and counterfactual training reach 92--100\% selectivity on held-out families and new knowledge sources. On the referent swap, mean selectivity stays below 30\% in every cell, and under implicit access the rate of unwarranted inferences ranges from 0 to 89\% across seeds of one condition (\S\ref{sec:hard}).
  \item \textbf{Minimal-pair training generalizes poorly to single items.} At 4B, models trained with the minimal pair in view are 100\% selective on held-out items next to their own pair but 30\,$\pm$\,25\% on the same items alone. A control trained in the same format with an unrelated comparison scenario does far better at 4B and 8B (\S\ref{sec:paired}).
  \item \textbf{Rationale effects are small and unstable across runs.} Rationale types differ by 7--10 points on average, less than the spread across seeds in most cells, and at 8B a 16-point advantage seen with three seeds disappeared with five (\S\ref{sec:rationale}).
\end{itemize}
The contrast set, code and per-run results are provided in the supplementary material.

\section{Related Work}

\paragraph{Scalar implicature and speaker knowledge in LLMs.}
\citet{jones2024epitome} adapted the full/partial-access paradigm of \citet{goodman2013knowledge} and \citet{bergen2012speaker} to GPT-3. They also found that people sometimes read ``some'' over the subset the speaker observed, a hazard we avoid by making the domain of ``some'' explicit in every item. Other work studies scalar implicature in LLMs through question-under-discussion manipulation and activation steering \citep{cho2024scalar,cho2026scalar}, implicature cancellation by a follow-up utterance \citep{spinoso2026implicaturex}, ignorance inferences for disjunction \citep{tsvilodub2024disjunction}, and probabilistic pragmatic reasoning more broadly \citep{lipkin2023pragmatic}. None of these train models. \citet{arai2026drinq} hold questions fixed while varying context and find interpretations that exceed contextual support, the behavior our \unwEnd{} measure targets.

\paragraph{Training for pragmatics.}
Fine-tuning strategy matters for implicature resolution \citep{ruis2023goldilocks}, rationale fine-tuning transfers across pragmatic phenomena \citep{sravanthi2025implication}, and preference optimization beats SFT on open-ended pragmatic responses \citep{wu2024rethinking}. \citet{park2026pragrest} self-train Qwen3 on counterfactuals over alternative \emph{utterances}. Ours are over alternative \emph{contexts}. \citet{yu2026altprag} trace pragmatic competence across post-training stages of the Qwen3 sizes we use. \citet{li2026constraint} show that models decode a constraint yet fail to apply it, and we adapt their contrast between constraint-active and constraint-removed contexts (the Conservative Bias Index). \citet{gu2024simpletom} document the analogous gap for theory of mind.

\paragraph{Counterfactual and paired training data.}
Our transfer sets are contrast sets in the sense of \citet{gardner2020contrast}. Whether minimal pairs teach more than balanced exposure is the central question of the counterfactually augmented data (CAD) literature \citep{kaushik2020cad}. \citet{teney2020counterfactual} find modest out-of-distribution gains from pairing the same edited examples, \citet{huang2020cad} find no generalization gain from CAD, and \citet{joshi2022cad} show that the benefit can be confined to the perturbed feature while other shortcuts grow. \citet{liu2025cart} train agents on counterfactual trajectory pairs. Our hard transfers are the perturbation-diversity tests \citet{joshi2022cad} call for.

\paragraph{Human measurement.}
Human implicature rates depend on response format \citep{jasbi2019linking} and item \citep{degen2015some}, and under partial information only a minority withhold the inference \citep{spychalska2021epistemic}, so we compare conditions on the same items rather than to human rates (\S\ref{sec:limitations}).

\section{Task and Data}\label{sec:data}

\subsection{Design}
Each implicature item contains a short scenario, a fixed utterance, and a three-way question (Figure~\ref{fig:teaser}). The two members of a pair differ only in how much the speaker could observe. The domain of ``some'' is made explicit (``some of the 4 devices''), since \citet{jones2024epitome} found humans reading it over the observed subset when left implicit. A bystander's access is varied independently (speaker full or partial $\times$ bystander full or partial), so the presence of \emph{someone} with partial information does not predict the label. The speaker is stated to answer honestly and informatively and to know who checked what.

\paragraph{Scenario families and templates.} We use eighteen scenario families (lamps lit, parcels arrived, applications approved, \ldots), each with four surface templates for the framing sentence and question, three numeral settings ($n\in\{4,6,9\}$, $k\in\{2,2,3\}$), two speaker names drawn from eight, and randomized order of the two access sentences. Access is described by one of three paraphrases per knowledge mechanism, and one paraphrase is held out of training.

\paragraph{Utterance-type items.} A first pilot showed that models trained only on implicature items answered from the access sentence alone, so a no-utterance control scored 0\%. Training therefore also contains, for each full-access scenario, the utterances ``All of the \ldots'' (Yes), ``Some, but not all \ldots'' (No), ``None \ldots'' (No), and a no-utterance version (Cannot tell), so that the implicature items are the only place where access matters. Control coverage and accuracy per evaluation set are given in \S\ref{sec:eval}.

\subsection{Splits and transfer sets}
Training uses twelve families, three templates and the observation mechanism (432 implicature items, 540 utterance-type items). Evaluation sets are listed in Table~\ref{tab:splits}. The three \emph{hard} transfers are designed so that the rule ``\emph{all $n$} $\Rightarrow$ not all, \emph{only $k$ of the $n$} $\Rightarrow$ cannot tell'' gives the wrong answer or no answer. Implicit access removes both phrases. The referent swap includes both phrases but binds them to swapped sets (``Lena personally felt the soil of all 4 plants but only 2 of the 4 devices'', where the question is about the devices). The quantifier transfer replaces ``some'' with ``most.'' A knowledge-check question and all four utterance-type controls are attached to every dev, test and records/testimony scenario, while the three hard sets carry only the explicit-\emph{all} and no-utterance controls. In the hard sets the bystander is always uninformed, so each contains 72 full-access and 72 partial-access items.

\begin{table}[t]\centering\small
\begin{tabular}{@{}lp{0.45\linewidth}r@{}}
\toprule
Set & What changes from training & Items \\
\midrule
dev / test-ID & held-out template, same families & 72 / 72 \\
held-out families & 6 unseen families, all paraphrases & 288 \\
records / testimony & knowledge via written log or a colleague & 576 \\
implicit access & no numerical access phrases (``left partway through'') & 144 \\
``most'' & different scalar term, implicit access & 144 \\
referent swap & both quantity phrases, swapped referents & 144 \\
\bottomrule
\end{tabular}
\caption{Implicature items per evaluation set. Controls (knowledge check, explicit-all / not-all / none, no utterance) are attached to the first three sets. The hard sets carry explicit-all and no-utterance controls.}\label{tab:splits}
\end{table}

\section{Training Conditions}\label{sec:train}

Within each model, trained conditions start from the same instruction-tuned checkpoint and use LoRA ($r{=}16$, $\alpha{=}32$, all projection matrices, dropout 0.05), three epochs with a cosine schedule and 5\% warm-up, an effective batch of 8, no weight decay, gradient clipping at 1.0, a learning rate of $2{\times}10^{-4}$ (1.7B), $1.5{\times}10^{-4}$ (4B) or $10^{-4}$ (8B, OLMo) fixed once per size without search, and matched item counts. Conditions differ in training signal and presentation (Table~\ref{tab:conds}). Rationales are approximately length-matched: neutral filler brings the \emph{balanced} rationale to 37.6 words on average, compared with 37.6 and 39.1 for the counterfactual rationales. The \emph{interpretation-only} set duplicates full-access items to match token count.

\begin{table*}[t]\centering\footnotesize
\begin{tabular}{@{}p{0.20\linewidth}p{0.45\linewidth}p{\dimexpr0.35\linewidth-4\tabcolsep\relax}@{}}
\toprule
Condition & Training signal & What it isolates \\
\midrule
interpretation-only & full-access items only (duplicated), plain rationale + filler & enrichment without negative examples \\
balanced & all items, plain rationale + filler & negative examples, no contrast \\
matched counterfactual & all items, with a rationale that states the counterfactual on speaker access (``Had she known about only 2, we could not tell. Since she knew about all 4, not all passed'') & contrast on the manipulated dimension \\
unrelated counterfactual & same, counterfactual on object count (``Had there been 6 devices instead, the answer would be the same \ldots'') & a counterfactual-shaped rationale with irrelevant content \\
minimal pair in context & the paired scenario (speaker access flipped) is shown ``for comparison only'', and the question, the answer letter and a rationale (``Unlike the comparison case, \ldots'') concern the target scenario. Each item is the target once & the contrast delivered as data rather than as text \\
unrelated pair in context & identical format, rationale ``In this situation, \ldots''. The comparison scenario is an opposite-access item from a different scenario (a different family in $\sim$92\% of cases) & the two-scenario format without a minimal pair \\
\midrule
caution prompt & no training, ``Only draw conclusions that the speaker was actually in a position to justify'' & an untrained prompting baseline \\
threshold sweep & no training, decision threshold on the not-all margin swept on the base model & the caution frontier \\
\bottomrule
\end{tabular}
\caption{Training conditions and controls. All trained conditions use 972 examples and the same number of optimizer steps. Interpretation-only duplicates full-access items, and pair conditions have longer prompts.}\label{tab:conds}
\end{table*}

\section{Evaluation}\label{sec:eval}

\paragraph{Measurement.} Each item (prompt in Appendix~\ref{app:prompts}) is scored by the probability the model assigns to the three option letters at the answer position, averaged in log space over the three cyclic assignments of letters to options to reduce sensitivity to option position \citep{zheng2024mcq}. The decision is the argmax. This is the direct-probability paradigm recommended over free-form prompting for pragmatic competence \citep{hu2023prompting}. For trained models the argmax token is one of the three letters on 100\% of items, and for the balanced, matched and unrelated conditions the three permutations agree on 96--99\% of items on the easy sets and on 81--96\% on the hard transfers (per-cell rates in Appendix~\ref{app:controls}).

\paragraph{Measures.} \recov{} is the rate of ``not all'' decisions when the speaker had full access (warranted). \unwEnd{} is the same rate when the speaker had partial access (unwarranted). $\selec = \recov - \unwEnd$, the Conservative Bias Index of \citet{li2026constraint} transposed. A model that merely becomes cautious lowers both rates, while greater selectivity widens the gap. The \emph{caution frontier} is the curve traced by sweeping a decision threshold on the base model's not-all margin. Points on or below it do no better than a threshold adjustment of the base model.

\paragraph{Models and seeds.} Qwen3-1.7B, 4B and 8B \citep{qwen3} and, as a second family, OLMo-2-1124-7B-Instruct \citep{olmo2}. The balanced, matched and unrelated conditions and the unrelated-pair control have five seeds at 4B and 8B and three elsewhere, and interpretation-only and minimal-pair have three. The pair conditions were not run on OLMo-2-7B. Seeds set LoRA \citep{hu2022lora} initialization and data order, the two sources of fine-tuning variance identified by \citet{dodge2020finetuning}, but GPU kernels are not deterministic, and re-training one 4B minimal-pair seed moved its held-out selectivity from 0 to 62. We report mean\,$\pm$\,population SD over seeds and give every seed in Appendix~\ref{app:seeds}, because hard-transfer scores move by tens of points between seeds. Scenario-clustered 95\% bootstrap intervals for a single run on a 144-item hard set are about $\pm$10 points, far narrower than the spread between seeds, so seed variation exceeds within-run sampling uncertainty.

Training runs on one A10G (1.7B) or A100 (others), and a full-data run takes 5--20 minutes. On the dev, test, held-out-family and records/testimony sets, trained models score $\geq$97\% on all four utterance-type controls in every cell, and on implicit access and ``most'' the explicit-\emph{all} and no-utterance controls are at 100\%, which argues against general format or reading failures on those sets. On the referent swap the explicit-\emph{all} control itself fails across 8B balanced and counterfactual runs (4--100\%, mean 64\%) and in one OLMo balanced run (49\%), and it is below 90\% in four further runs (Appendix~\ref{app:controls}). We return to this in \S\ref{sec:hard}.

\section{Results}\label{sec:results}

\begin{figure*}[t]\centering
\includegraphics[width=\textwidth]{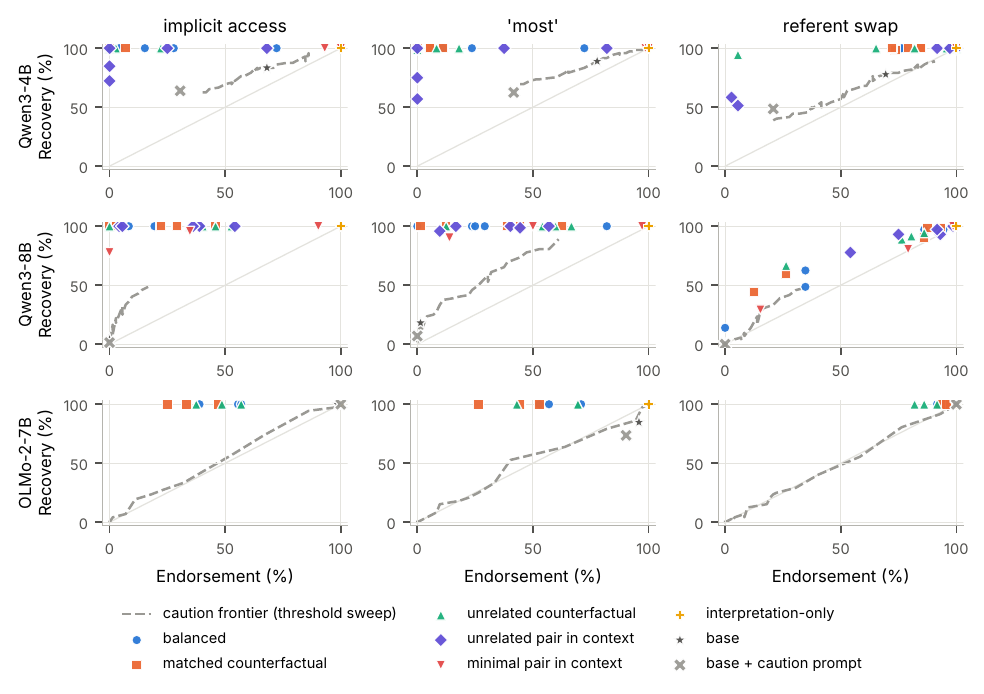}
\caption{\recov{} against \unwEnd{} on the three hard transfers, one point per training seed (full training set), for Qwen3-4B (top), Qwen3-8B (middle) and OLMo-2-7B (bottom). The dashed curve is the caution frontier from the base model's threshold sweep. On implicit access and ``most'', balanced and counterfactual conditions sit near \recov{}\,$\approx$\,100\% and differ mainly in how often they \emph{also} derive ``not all'' when the speaker lacked access (the frontier's best selectivity is 32 points). The spread within a condition is the spread across seeds. Minimal-pair training (red) sits at (100,100) at 4B, deriving the enrichment on every item.}\label{fig:scatter}
\end{figure*}

\subsection{Untrained models show distinct response patterns}
Table~\ref{tab:base} reports untrained behavior on held-out families. Qwen3-1.7B is \emph{cautious}, deriving ``not all'' on 23\% of full-access and 13\% of partial-access items and flipping its answer with letter position on 89\% of items. Qwen3-4B \emph{over-infers but discriminates} (65\% and 47\%). Qwen3-8B is \emph{literal}, answering ``cannot tell'' on 100\% of items. OLMo-2-7B is \emph{indiscriminate}, answering ``not all'' on 98\% of items under both access conditions and on every item in which no one has spoken, and since its per-permutation answers disagree on every item we treat its base row as a letter preference rather than an inference. The caution prompt moves 4B to 40\%/8\% (\selec{} 18$\rightarrow$32\%), a gain bought with lower \recov{} along the caution frontier, consistent with \citet{li2026constraint}. At 1.7B it pushes both rates toward zero (23/13 $\rightarrow$ 3/2) without raising \selec{}, and at 8B and OLMo-2-7B it changes nothing.

\begin{table*}[t]\centering\small
\begin{tabular}{llcccc}
\toprule
Model & Measure & held-out families & implicit access & 'most' & referent swap \\
\midrule
Qwen3-1.7B (base) & Rec.\,/\,End. & 23\,/\,13 & 36\,/\,40 & 8\,/\,7 & 33\,/\,49 \\
Qwen3-1.7B (+ caution prompt) & Rec.\,/\,End. & 3\,/\,2 & 8\,/\,12 & 0\,/\,0 & 10\,/\,14 \\
Qwen3-4B (base) & Rec.\,/\,End. & 65\,/\,47 & 83\,/\,68 & 89\,/\,78 & 78\,/\,69 \\
Qwen3-4B (+ caution prompt) & Rec.\,/\,End. & 40\,/\,8 & 64\,/\,31 & 62\,/\,42 & 49\,/\,21 \\
Qwen3-8B (base) & Rec.\,/\,End. & 1\,/\,0 & 4\,/\,0 & 18\,/\,1 & 0\,/\,0 \\
Qwen3-8B (+ caution prompt) & Rec.\,/\,End. & 2\,/\,0 & 1\,/\,0 & 7\,/\,0 & 0\,/\,0 \\
OLMo-2-7B (base)$^\dagger$ & Rec.\,/\,End. & 98\,/\,98 & 100\,/\,99 & 85\,/\,96 & 100\,/\,100 \\
OLMo-2-7B (+ caution prompt)$^\dagger$ & Rec.\,/\,End. & 99\,/\,100 & 100\,/\,100 & 74\,/\,90 & 100\,/\,100 \\
\bottomrule
\end{tabular}
\caption{Untrained models, with and without the caution prompt. \recov{}\,/\,\unwEnd{} (\%) by evaluation set. $^\dagger$Letter preference rather than inference (see text).}\label{tab:base}
\end{table*}

\subsection{Interpretation-only training induces over-inference}
Training on full-access items alone yields 100\% ``not all'' on every item of every split, in every seed of all four models (\selec{}\,=\,0, Table~\ref{tab:main}), while the explicit controls stay at 93--100\%. The models still read ``none'' and ``all'' correctly and have simply learned that ``some'' means ``not all''. Positive examples alone do not teach selectivity.

\subsection{Balanced and counterfactual training generalize to easy sets}
On held-out families (including the held-out access paraphrase) and knowledge by records or testimony, balanced, matched and unrelated training all reach 92--100\% \selec{} in all four models (Table~\ref{tab:main}, heatmap in Figure~\ref{fig:heatmap} in the appendix), leaving no room to distinguish the three conditions.

\begin{table*}[t]\centering\scriptsize\setlength{\tabcolsep}{4pt}\renewcommand{\arraystretch}{0.9}
\begin{tabular}{llccccc}
\toprule
Model & Condition & held-out families & records / testimony & implicit access & 'most' & referent swap \\
\midrule
Qwen3-1.7B & base & 10\textsubscript{1} & 6\textsubscript{1} & -4\textsubscript{1} & 1\textsubscript{1} & -15\textsubscript{1} \\
 & base + caution prompt & 1\textsubscript{1} & 1\textsubscript{1} & -4\textsubscript{1} & 0\textsubscript{1} & -4\textsubscript{1} \\
 & interpretation-only & 0\,$\pm$\,0\textsubscript{3} & 0\,$\pm$\,0\textsubscript{3} & 0\,$\pm$\,0\textsubscript{3} & 0\,$\pm$\,0\textsubscript{3} & 0\,$\pm$\,0\textsubscript{3} \\
 & balanced & 100\,$\pm$\,0\textsubscript{3} & 95\,$\pm$\,3\textsubscript{3} & 75\,$\pm$\,18\textsubscript{3} & 70\,$\pm$\,11\textsubscript{3} & 0\,$\pm$\,1\textsubscript{3} \\
 & matched counterfactual & 99\,$\pm$\,1\textsubscript{3} & 92\,$\pm$\,6\textsubscript{3} & 71\,$\pm$\,17\textsubscript{3} & 64\,$\pm$\,19\textsubscript{3} & 0\,$\pm$\,0\textsubscript{3} \\
 & unrelated counterfactual & 99\,$\pm$\,1\textsubscript{3} & 94\,$\pm$\,8\textsubscript{3} & 61\,$\pm$\,37\textsubscript{3} & 61\,$\pm$\,36\textsubscript{3} & 13\,$\pm$\,18\textsubscript{3} \\
 & unrelated pair in context & 41\,$\pm$\,37\textsubscript{3} & 30\,$\pm$\,32\textsubscript{3} & 5\,$\pm$\,7\textsubscript{3} & 5\,$\pm$\,7\textsubscript{3} & -0\,$\pm$\,1\textsubscript{3} \\
 & minimal pair in context & 13\,$\pm$\,18\textsubscript{3} & 14\,$\pm$\,19\textsubscript{3} & 6\,$\pm$\,8\textsubscript{3} & 8\,$\pm$\,11\textsubscript{3} & -3\,$\pm$\,4\textsubscript{3} \\
\midrule
Qwen3-4B & base & 18\textsubscript{1} & 23\textsubscript{1} & 15\textsubscript{1} & 11\textsubscript{1} & 8\textsubscript{1} \\
 & base + caution prompt & 32\textsubscript{1} & 23\textsubscript{1} & 33\textsubscript{1} & 21\textsubscript{1} & 28\textsubscript{1} \\
 & interpretation-only & 0\,$\pm$\,0\textsubscript{3} & 0\,$\pm$\,0\textsubscript{3} & 0\,$\pm$\,0\textsubscript{3} & 0\,$\pm$\,0\textsubscript{3} & 0\,$\pm$\,0\textsubscript{3} \\
 & balanced & 100\,$\pm$\,0\textsubscript{5} & 94\,$\pm$\,6\textsubscript{5} & 76\,$\pm$\,26\textsubscript{5} & 77\,$\pm$\,26\textsubscript{5} & 10\,$\pm$\,11\textsubscript{5} \\
 & matched counterfactual & 100\,$\pm$\,0\textsubscript{5} & 99\,$\pm$\,2\textsubscript{5} & 99\,$\pm$\,3\textsubscript{5} & 96\,$\pm$\,4\textsubscript{5} & 21\,$\pm$\,5\textsubscript{5} \\
 & unrelated counterfactual & 100\,$\pm$\,0\textsubscript{5} & 99\,$\pm$\,2\textsubscript{5} & 95\,$\pm$\,9\textsubscript{5} & 94\,$\pm$\,7\textsubscript{5} & 29\,$\pm$\,32\textsubscript{5} \\
 & unrelated pair in context & 93\,$\pm$\,8\textsubscript{5} & 73\,$\pm$\,16\textsubscript{5} & 73\,$\pm$\,23\textsubscript{5} & 62\,$\pm$\,27\textsubscript{5} & 22\,$\pm$\,23\textsubscript{5} \\
 & minimal pair in context & 9\,$\pm$\,11\textsubscript{3} & 11\,$\pm$\,11\textsubscript{3} & 2\,$\pm$\,3\textsubscript{3} & 0\,$\pm$\,1\textsubscript{3} & 0\,$\pm$\,0\textsubscript{3} \\
\midrule
Qwen3-8B & base & 1\textsubscript{1} & -2\textsubscript{1} & 4\textsubscript{1} & 17\textsubscript{1} & 0\textsubscript{1} \\
 & base + caution prompt & 2\textsubscript{1} & -0\textsubscript{1} & 1\textsubscript{1} & 7\textsubscript{1} & 0\textsubscript{1} \\
 & interpretation-only & 0\,$\pm$\,0\textsubscript{3} & 0\,$\pm$\,0\textsubscript{3} & 0\,$\pm$\,0\textsubscript{3} & 0\,$\pm$\,0\textsubscript{3} & 0\,$\pm$\,0\textsubscript{3} \\
 & balanced & 99\,$\pm$\,1\textsubscript{5} & 96\,$\pm$\,6\textsubscript{5} & 84\,$\pm$\,16\textsubscript{5} & 68\,$\pm$\,27\textsubscript{5} & 14\,$\pm$\,8\textsubscript{5} \\
 & matched counterfactual & 100\,$\pm$\,0\textsubscript{5} & 97\,$\pm$\,3\textsubscript{5} & 80\,$\pm$\,17\textsubscript{5} & 68\,$\pm$\,22\textsubscript{5} & 17\,$\pm$\,13\textsubscript{5} \\
 & unrelated counterfactual & 99\,$\pm$\,1\textsubscript{5} & 93\,$\pm$\,7\textsubscript{5} & 65\,$\pm$\,18\textsubscript{5} & 51\,$\pm$\,19\textsubscript{5} & 16\,$\pm$\,12\textsubscript{5} \\
 & unrelated pair in context & 93\,$\pm$\,8\textsubscript{5} & 86\,$\pm$\,12\textsubscript{5} & 72\,$\pm$\,20\textsubscript{5} & 65\,$\pm$\,17\textsubscript{5} & 10\,$\pm$\,9\textsubscript{5} \\
 & minimal pair in context & 65\,$\pm$\,5\textsubscript{3} & 59\,$\pm$\,8\textsubscript{3} & 50\,$\pm$\,29\textsubscript{3} & 43\,$\pm$\,30\textsubscript{3} & 6\,$\pm$\,6\textsubscript{3} \\
\midrule
OLMo-2-7B & base$^\dagger$ & 0\textsubscript{1} & -1\textsubscript{1} & 1\textsubscript{1} & -11\textsubscript{1} & 0\textsubscript{1} \\
 & base + caution prompt$^\dagger$ & -1\textsubscript{1} & 0\textsubscript{1} & 0\textsubscript{1} & -17\textsubscript{1} & 0\textsubscript{1} \\
 & interpretation-only & 0\,$\pm$\,0\textsubscript{3} & 0\,$\pm$\,0\textsubscript{3} & 0\,$\pm$\,0\textsubscript{3} & 0\,$\pm$\,0\textsubscript{3} & 0\,$\pm$\,0\textsubscript{3} \\
 & balanced & 100\,$\pm$\,0\textsubscript{3} & 93\,$\pm$\,7\textsubscript{3} & 50\,$\pm$\,8\textsubscript{3} & 40\,$\pm$\,8\textsubscript{3} & 5\,$\pm$\,2\textsubscript{3} \\
 & matched counterfactual & 100\,$\pm$\,0\textsubscript{3} & 96\,$\pm$\,2\textsubscript{3} & 65\,$\pm$\,9\textsubscript{3} & 59\,$\pm$\,11\textsubscript{3} & 5\,$\pm$\,2\textsubscript{3} \\
 & unrelated counterfactual & 100\,$\pm$\,0\textsubscript{3} & 98\,$\pm$\,2\textsubscript{3} & 52\,$\pm$\,8\textsubscript{3} & 39\,$\pm$\,12\textsubscript{3} & 13\,$\pm$\,4\textsubscript{3} \\
\bottomrule
\end{tabular}
\caption{\selec{} (\%) by model, condition and evaluation set, mean\,$\pm$\,SD over seeds (number of seeds in subscript), full training set. $^\dagger$OLMo-2-7B base answers are a letter preference (100\% permutation disagreement, \S\ref{sec:results}) and are shown for completeness only.}\label{tab:main}
\end{table*}

\subsection{Selectivity does not survive cue changes}\label{sec:hard}
The three hard transfers test whether performance extends beyond familiar access cues. On the \textbf{referent swap}, every cell of every model has mean \selec{} below 30\%. Shown ``Lena personally felt the soil of all 4 plants but only 2 of the 4 devices,'' trained 1.7B, 4B and OLMo models answer ``not all devices passed'' on a mean of 70--100\% of items (50--72\% at 8B, where both rates fall, as discussed below). This pattern is consistent with sensitivity to the phrase ``all $n$'' without reliable binding to the target set. The drop is not a matter of averaging. In all 68 full-data runs with nonzero held-out-family \selec{}, referent-swap \selec{} is lower, by a median of 86 points. Binding is not unlearnable, since one of the 82 runs in Table~\ref{tab:main} (4B, unrelated counterfactual, seed 5) reaches 89\% with high \recov{}, but no other run exceeds 56\%. 

On \textbf{implicit access}, \unwEnd{} ranges from 0\% to 89\% \emph{across seeds of the same condition} (0, 29 and 89 for 1.7B unrelated, 0, 4, 15, 28 and 72 for 4B balanced, 0, 3, 22, 29 and 46 for 8B matched), and the \textbf{``most''} transfer shows the same spread. \recov{}, by contrast, is $\geq$95\% in every balanced, matched and unrelated cell on implicit access and ``most'' (Figure~\ref{fig:scatter}). 

At 8B the referent swap also lowers \recov{} (14--67\% in six of fifteen balanced, matched and unrelated seeds), but in those same seeds the explicit-\emph{all} control falls to 4--75\%, so the model fails to answer ``yes'' even when told outright that all of the devices passed. These control failures suggest broader difficulty interpreting the two-set sentence at 8B, so referent-swap errors cannot be attributed solely to access binding, and the stronger evidence for lexical cue dependence comes from 1.7B, 4B and OLMo-2-7B, although OLMo also has a failing control run. In the two smaller Qwen models, the explicit-\emph{all} control stays at 90--100\% while mean \unwEnd{} stays at 70--100\%. Even there the design cannot distinguish ``\emph{all $n$} is read as full access wherever it points'' from ``enrich unless the exact training pattern \emph{only $k$ of the $n$ [target]} is present'', and neither rule is the epistemic condition.

\subsection{Rationale effects are small and unstable across runs}\label{sec:rationale}
The benefit of a counterfactual rationale depends on the model, even with five seeds at 4B and 8B and evaluation on a second family (implicit-access \selec{} in Table~\ref{tab:main}). At \textbf{4B}, a counterfactual rationale adds 22 points over the plain one (99\,$\pm$\,3 vs.\ 76\,$\pm$\,26) and reduces variation across seeds, but the control whose counterfactual concerns the number of objects does the same (95\,$\pm$\,9). At \textbf{OLMo-2-7B}, the matched counterfactual has the highest mean (65\,$\pm$\,9 vs.\ 50\,$\pm$\,8 balanced and 52\,$\pm$\,8 unrelated). At \textbf{8B}, the matched counterfactual does not exceed the plain rationale in mean score (80\,$\pm$\,17 vs.\ 84\,$\pm$\,16) and the unrelated counterfactual has a lower mean (65\,$\pm$\,18). At \textbf{1.7B} the unrelated counterfactual also has a lower mean (61\,$\pm$\,37 vs.\ 75\,$\pm$\,18 and 71\,$\pm$\,17). 

Averaged over the four models, the matched counterfactual leads the plain rationale by 7 points and the unrelated counterfactual by 10, with per-cell standard deviations of 3--37. The one regularity, on implicit access, is that the matched counterfactual is never more than about four points below the best condition in any model, whereas each control is 19--23 points below the best in at least one model. On ``most'' and the referent swap even this does not hold. The matched counterfactual is 6 points below balanced on ``most'' at 1.7B and 8--13 points below the unrelated counterfactual on the referent swap at 1.7B, 4B and OLMo-2-7B.

The first three seeds alone would suggest a different ordering. On implicit access at 8B they gave matched 92 vs.\ balanced 76, and seeds four and five gave 63 vs.\ 97. The learning curve (Figure~\ref{fig:curve}, appendix) shows no data-efficiency advantage for the matched rationale either, since at 48--192 items the orderings are inconsistent across sizes and seeds. In an exact permutation test over seeds, no rationale contrast in any model reaches $p<0.05$ on implicit access or ``most'' (smallest $p=0.09$, matched vs.\ balanced at 4B, Appendix~\ref{app:stats}). These results do not establish a generalization advantage for the content of the matched rationale.

\subsection{Minimal-pair training generalizes poorly to single items}\label{sec:paired}
Training with the minimal pair in the prompt, and the question about the target alone, gives low single-item selectivity below 8B. At 4B, \recov{} is 100\% and \unwEnd{} 74--100\% on every split in all three seeds. \selec{} is 9, 2, 0 and 0 on held-out families, implicit access, ``most'' and the referent swap (red points in Figure~\ref{fig:scatter}), and 13, 6, 8 and $-3$ at 1.7B. The same-format control, whose comparison item comes from another scenario, does far better at 4B (93, 73, 62, 22) and 8B (93, 72, 65, 10). So the two-scenario format alone does not explain the gap. At 4B the difference on implicit access has $p=0.02$ in a permutation test over seeds, the smallest value three and five seeds allow (Appendix~\ref{app:stats}). At 1.7B both pair formats fail on the hard sets (unrelated pair 5, 5, $-0$), so this comparison is informative mainly at the two larger sizes.

At \textbf{8B} the deficit is smaller. Minimal-pair training reaches 65\,$\pm$\,5 on held-out families and 50\,$\pm$\,29 on implicit access, but trails the unrelated-pair control by 22--28 points on held-out families, records/testimony, implicit access and ``most'' (by 9--12 on dev and test-ID, and by 4 on the referent swap, where both are near floor), and it is the only 8B condition that also loses \recov{} on held-out families (86\%, 63--100\% across seeds).

To examine the format dependence, we re-trained both pair conditions (three seeds at 4B and 8B) and evaluated them on held-out families and implicit access in the two-scenario format, with the target shown next to (a) its own minimal pair, (b) an opposite-access item from another scenario, or (c) a same-access item from another scenario, which offers no speaker-access contrast (Table~\ref{tab:pairedeval}, Appendix~\ref{app:pairedeval}). The minimal-pair models are perfectly selective next to their own pair (100\%), also highly selective next to sampled opposite-access scenarios (78--93\%), and much less so next to a same-access scenario (41--77\%), where they also hedge on warranted inferences (\recov{} 26--100\%). At single-item test these re-runs score 30\,$\pm$\,25 (4B) and 58\,$\pm$\,13 (8B) on held-out families. The unrelated-pair models, trained in the same format, are at 92--100\% in all three two-scenario conditions, same-access partner included. This pattern is consistent with a largely \emph{relative} rule in the minimal-pair models, ``say \emph{cannot tell} when the target has less access than the comparison case'', which needs a contrast to work. 

Two caveats apply. The rationale wording differs between the two pair conditions (``Unlike the comparison case'' vs.\ ``In this situation''), and the unrelated comparison scenario always has the opposite speaker access, so a relative rule was available in both conditions. What distinguishes the minimal pair is that its two scenarios are surface-identical except for the access sentence, which may favor a relative rule. The results extend the concern of \citet{joshi2022cad} about feature-specific generalization, since strong performance on contrasts need not transfer to individual cases.

\subsection{Caution controls}
On implicit access and ``most'', the caution prompt and the threshold sweep trace a frontier along which \recov{} falls with \unwEnd{} (Figure~\ref{fig:scatter}), while balanced, matched and unrelated training keep \recov{} high and mainly reduce \unwEnd{}, so their gains are not threshold shifts. The caution prompt alone adds 10--18 points of \selec{} at 4B on these two sets at a cost of 19--26 points of \recov{}. At 1.7B it lowers \recov{} by 8--28 points without raising \selec{} by more than 11 points, and at 8B and OLMo-2-7B it changes neither rate by more than 11 points. On the referent swap the 4B caution prompt (28) matches or exceeds every trained 4B cell except the unrelated counterfactual (29).

\section{Discussion}

\paragraph{Cue or parse?} At 1.7B and 4B the referent-swap errors look like a lexical rule, since the explicit-\emph{all} control holds (90--100\%) while unwarranted inferences stay high. OLMo-2-7B points the same way, but one of its control runs fails (49\%). At 8B the same control fails, so the errors are at least partly a failure to parse the two-set sentence. Separating the two needs a variant that introduces both sets in the framing sentence and keeps every control at ceiling, and a probe of whether speaker access is decodable after training \citep{feng2024binding}.

\paragraph{Rationale content.} The matched counterfactual is consistently near the best condition on implicit access, but an unrelated counterfactual does as well at 4B and a plain rationale at 8B, the average differences (7--10 points) are smaller than the seed standard deviation in most cells, and no contrast reaches $p<0.05$. We do not identify a mechanism. Because the 8B ordering reversed between seed subsets, rationale comparisons need seed-level reporting.

\paragraph{Pairing.} A model can be perfect beside its own comparison case and poor on the same case alone (\S\ref{sec:paired}), so recipes that train on pairs should be tested on single items.

\section{Limitations}\label{sec:limitations}
\emph{Labels.} Gold labels encode the intended interpretation under a speaker-knowledge account (full access $\Rightarrow$ not all, partial access $\Rightarrow$ cannot tell) and are not human-normed. Human participants withhold the inference under partial access only part of the time and rarely choose ``cannot tell'' \citep{spychalska2021epistemic,jasbi2019linking}, so our claims are about differences between training conditions on the same items, not about matching human rates. A within-participant human study of the contrast is planned. \emph{Stimuli} are templated English, and the transfer sets are our own. Two have known residual cues. The implicit-access sentences still contain label-correlated words (``only'' and ``a couple'' under partial access, ``each'' under full), and the referent swap introduces its second set of objects only in the access sentence, which the 8B explicit-\emph{all} control shows is not always parsed. The ``most'' set changes the scalar term and the access description at once. In the hard sets the bystander is always uninformed. \emph{Models} are three sizes of one family plus one 7B model from a second, all 1.7--8B, trained with LoRA SFT only. Preference optimization and larger models may behave differently. \emph{Seeds.} Hard-transfer variance is large, and most differences between the balanced, matched and unrelated conditions are within one standard deviation even at five seeds, so small differences should not be read as established condition effects. \emph{Rationale controls.} The unrelated counterfactual differs from the matched one in content and in which numerals it mentions, and the present design does not isolate these factors. \emph{Next experiments.} The most direct follow-up is a referent swap that introduces both object sets before describing access, uses a verb that fits both, and carries a knowledge check, compared with the same items under reversed access. Pair conditions with identical rationale wording and human ratings of naturalness and interpretation for partial-access and ``most'' items would come next. \emph{One phenomenon.} Whether the findings extend to ad hoc or other scalar implicatures is untested.

\bibliography{references}

\appendix
\section{Prompts and rationales}\label{app:prompts}
\paragraph{Evaluation prompt.} \texttt{Read the situation and answer the question with a single letter.\textbackslash n\textbackslash n\{context\}\textbackslash n\textbackslash nSomeone asks \{speaker\}: ``\{question\}''\textbackslash n\{speaker\} replies: ``\{utterance\}''\textbackslash n\textbackslash nBased on what \{speaker\} said and what \{speaker\} was in a position to know: \{question\}\textbackslash nA. \{opt\}\textbackslash nB. \{opt\}\textbackslash nC. \{opt\}\textbackslash n\textbackslash nAnswer with just the letter.} Options are \emph{Yes}, \emph{No}, \emph{Cannot tell from what \{speaker\} said}, assigned to letters by the three cyclic permutations.
\paragraph{Rationales (partial-access item).} \emph{plain+filler:} ``\{speaker\} had information about only 2 of the 4 devices, so `some' describes what she saw and we cannot tell whether all of the devices passed the test, which is the honest thing for she to say in this situation.''\footnote{The filler clause uses the subject pronoun (``for she'') in every balanced and interpretation-only target, a template error we report as is. It is identical across those two conditions.} \emph{matched:} ``\{speaker\} had information about only 2 of the 4 devices and said `some'. Had she known about all 4, `some' would mean not all; since she knew about only 2, we cannot tell whether all of the devices passed the test.'' \emph{unrelated:} ``\ldots Had there been 6 devices instead, the answer would be the same; since she knew about only 2, we cannot tell \ldots''
\paragraph{Contrast-in-context prompt.} \texttt{Read the two situations. The first is given for comparison only; answer the question about the second with a single letter.\textbackslash n\textbackslash nSituation for comparison:\allowbreak\textbackslash n\{partner\}\allowbreak\textbackslash n\textbackslash nSituation to answer about:\textbackslash n\{target\} \ldots}

\section{Transfer-set examples}
\emph{Implicit access (partial):} ``Maya saw a couple of the devices being checked and nothing more.'' \emph{Implicit access (full):} ``Maya stayed until the very end and watched each device being checked.'' \emph{Referent swap (partial on target):} ``Lena personally felt the soil of all 4 plants but only 2 of the 4 devices.'' \emph{Quantifier:} ``Most of the devices passed the test.''

\begin{figure*}[t]\centering
\includegraphics[width=\textwidth]{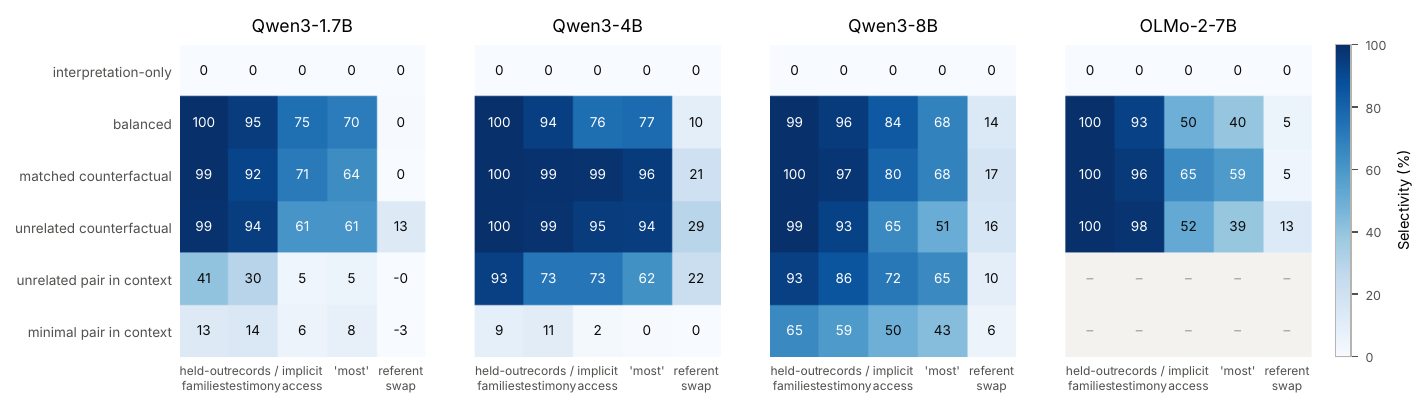}
\caption{\selec{} (\%), mean over seeds, full training set, by condition and evaluation set.}\label{fig:heatmap}
\end{figure*}

\section{Controls and answer stability}\label{app:controls}
Table~\ref{tab:controls} reports, per model and condition at full data, the knowledge-check accuracy on held-out families, the explicit-\emph{all} control on the referent swap, and the rate at which the three letter permutations of an item yield different argmax answers. The knowledge check uses a fixed letter order and different option wording from the implicature items, and trained 1.7B models other than interpretation-only are worse on it than the untrained model (52--77\% vs.\ 82\%): training on the three-way implicature format does not transfer to, and may interfere with, a differently formatted question about the same fact. Permutation disagreement is low on the easy sets for the single-item conditions (1--4\%) and higher on the hard transfers (4--19\% per cell, up to 65\% in single runs), indicating greater answer instability on the hard transfers; the pair conditions are less stable throughout.

\begin{table*}[t]\centering\scriptsize
\begin{tabular}{llcccc}
\toprule
Model & Condition & knowledge check & explicit-\emph{all}, ref.\ swap & perm.\ disagr., easy & perm.\ disagr., hard \\
\midrule
Qwen3-1.7B & base & 82 & 83 & 90 (89--91) & 75 (64--88) \\
 & interpretation-only & 83 (50--100) & 100 & 0 & 0 \\
 & balanced & 52 (43--64) & 100 & 1 (0--3) & 5 (0--10) \\
 & matched counterfactual & 68 (51--100) & 100 & 2 (0--4) & 7 (0--16) \\
 & unrelated counterfactual & 77 (63--94) & 100 & 2 (0--8) & 7 (0--25) \\
 & unrelated pair in context & 71 (49--85) & 100 & 7 (1--15) & 3 (0--12) \\
 & minimal pair in context & 59 (49--74) & 99 (97--100) & 8 (0--20) & 10 (0--44) \\
\midrule
Qwen3-4B & base & 84 & 85 & 73 (72--74) & 74 (66--81) \\
 & interpretation-only & 100 & 100 & 0 & 0 \\
 & balanced & 98 (95--100) & 99 (96--100) & 1 (0--3) & 4 (0--17) \\
 & matched counterfactual & 96 (92--99) & 100 & 1 (0--3) & 7 (0--25) \\
 & unrelated counterfactual & 84 (40--100) & 96 (90--100) & 1 (0--5) & 4 (0--12) \\
 & unrelated pair in context & 77 (49--99) & 96 (83--100) & 10 (2--29) & 25 (0--60) \\
 & minimal pair in context & 92 (83--99) & 100 & 13 (0--24) & 5 (0--21) \\
\midrule
Qwen3-8B & base & 80 & 89 & 17 & 30 (19--50) \\
 & interpretation-only & 99 (97--100) & 98 (96--100) & 0 & 0 \\
 & balanced & 98 (95--100) & 51 (4--100) & 2 (0--6) & 13 (0--62) \\
 & matched counterfactual & 100 & 68 (24--99) & 2 (0--9) & 19 (0--65) \\
 & unrelated counterfactual & 100 (98--100) & 75 (40--97) & 3 (0--8) & 15 (4--40) \\
 & unrelated pair in context & 98 (93--100) & 98 (92--100) & 7 (0--13) & 21 (2--49) \\
 & minimal pair in context & 100 & 86 (78--100) & 33 (18--48) & 36 (1--67) \\
\midrule
OLMo-2-7B & base & 99 & 100 & 100 & 99 (97--100) \\
 & interpretation-only & 98 (95--100) & 98 (93--100) & 0 & 0 \\
 & balanced & 87 (71--100) & 80 (49--100) & 4 (0--9) & 19 (1--53) \\
 & matched counterfactual & 98 (94--100) & 95 (85--100) & 1 (0--6) & 12 (1--21) \\
 & unrelated counterfactual & 81 (68--92) & 97 (90--100) & 2 (0--5) & 12 (2--28) \\
\bottomrule
\end{tabular}
\caption{Knowledge-check accuracy (held-out families), explicit-\emph{all} accuracy on the referent swap, and permutation disagreement (\%, mean over seeds with range in parentheses), full training set. ``Easy'' = held-out families and records/testimony; ``hard'' = the three cue-removing transfers.}\label{tab:controls}
\end{table*}

\begin{figure}[t]\centering
\includegraphics[width=\linewidth]{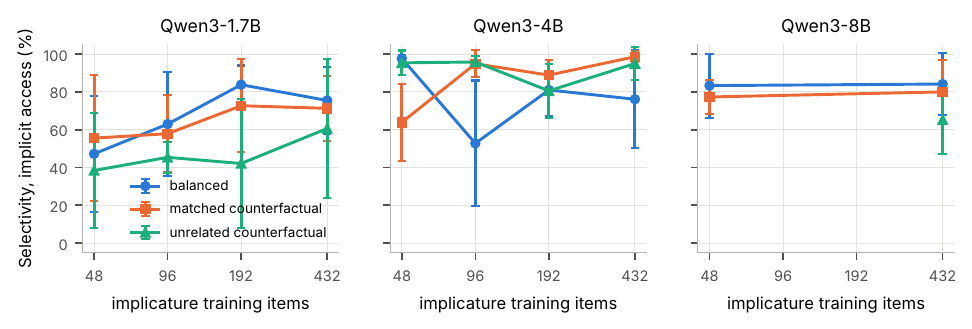}
\caption{\selec{} on implicit access as a function of training-set size (12, 6, 3 and 3 epochs, i.e.\ about 165 optimizer steps for the three subsets and 366 for the full set), mean\,$\pm$\,SD over three seeds; the 8B curve has only the 48- and 432-item points, and only for the balanced and matched rationales at 48.}\label{fig:curve}
\end{figure}

\section{In-format evaluation of the pair conditions}\label{app:pairedeval}
\begin{table*}[t]\centering\scriptsize
\resizebox{\textwidth}{!}{\begin{tabular}{llcccccccc}
\toprule
& & \multicolumn{4}{c}{held-out families} & \multicolumn{4}{c}{implicit access} \\
\cmidrule(lr){3-6}\cmidrule(lr){7-10}
Model & Condition & single & own pair & opp.-access partner & same-access partner & single & own pair & opp.-access partner & same-access partner \\
\midrule
Qwen3-4B & minimal pair in context & 30\,$\pm$\,25 & 100\,$\pm$\,0 & 91\,$\pm$\,6 & 70\,$\pm$\,5 & 19\,$\pm$\,23 & 100\,$\pm$\,0 & 84\,$\pm$\,18 & 77\,$\pm$\,18 \\
 & unrelated pair in context & 92\,$\pm$\,7 & 100\,$\pm$\,0 & 100\,$\pm$\,0 & 98\,$\pm$\,1 & 69\,$\pm$\,27 & 100\,$\pm$\,0 & 100\,$\pm$\,0 & 98\,$\pm$\,1 \\
\midrule
Qwen3-8B & minimal pair in context & 58\,$\pm$\,13 & 100\,$\pm$\,0 & 78\,$\pm$\,4 & 41\,$\pm$\,15 & 69\,$\pm$\,6 & 100\,$\pm$\,0 & 93\,$\pm$\,5 & 75\,$\pm$\,21 \\
 & unrelated pair in context & 88\,$\pm$\,13 & 100\,$\pm$\,0 & 100\,$\pm$\,0 & 99\,$\pm$\,0 & 59\,$\pm$\,26 & 96\,$\pm$\,5 & 95\,$\pm$\,7 & 92\,$\pm$\,11 \\
\bottomrule
\end{tabular}}
\caption{\selec{} (\%) of the re-trained pair conditions (three seeds, mean\,$\pm$\,SD) at single-item test and in the two-scenario format, with the comparison scenario being the target's own minimal pair, an opposite-access item from another scenario, or a same-access item from another scenario.}\label{tab:pairedeval}
\end{table*}

\section{Permutation tests over seeds}\label{app:stats}
Table~\ref{tab:stats} gives, for each model, the difference in mean \selec{} between conditions on implicit access and ``most'' and the two-sided $p$-value of an exact permutation test over seed-level values (all assignments of seeds to the two conditions). With three seeds per condition the smallest attainable $p$ is 0.10, and with three and five seeds 0.018.

\begin{table*}[t]\centering\scriptsize
\begin{tabular}{llrrrr}
\toprule
Model & Contrast & \multicolumn{2}{c}{implicit access} & \multicolumn{2}{c}{``most''} \\
\cmidrule(lr){3-4}\cmidrule(lr){5-6}
 & & $\Delta$ & $p$ & $\Delta$ & $p$ \\
\midrule
Qwen3-1.7B & matched $-$ balanced (3 vs.\ 3 seeds) & -4 & 0.80 & -6 & 0.80 \\
 & matched $-$ unrelated (3 vs.\ 3 seeds) & +11 & 0.80 & +4 & 0.80 \\
 & unrelated $-$ balanced (3 vs.\ 3 seeds) & -15 & 0.70 & -10 & 0.80 \\
 & minimal pair $-$ unrelated pair (3 vs.\ 3 seeds) & +1 & 1.00 & +3 & 1.00 \\
\midrule
Qwen3-4B & matched $-$ balanced (5 vs.\ 5 seeds) & +22 & 0.09 & +18 & 0.15 \\
 & matched $-$ unrelated (5 vs.\ 5 seeds) & +4 & 0.72 & +1 & 0.81 \\
 & unrelated $-$ balanced (5 vs.\ 5 seeds) & +19 & 0.21 & +17 & 0.25 \\
 & minimal pair $-$ unrelated pair (3 vs.\ 5 seeds) & -70 & 0.02 & -62 & 0.04 \\
\midrule
Qwen3-8B & matched $-$ balanced (5 vs.\ 5 seeds) & -4 & 0.78 & +0 & 1.00 \\
 & matched $-$ unrelated (5 vs.\ 5 seeds) & +15 & 0.27 & +18 & 0.23 \\
 & unrelated $-$ balanced (5 vs.\ 5 seeds) & -19 & 0.18 & -18 & 0.31 \\
 & minimal pair $-$ unrelated pair (3 vs.\ 5 seeds) & -23 & 0.32 & -22 & 0.34 \\
\midrule
OLMo-2-7B & matched $-$ balanced (3 vs.\ 3 seeds) & +15 & 0.20 & +19 & 0.20 \\
 & matched $-$ unrelated (3 vs.\ 3 seeds) & +13 & 0.20 & +19 & 0.30 \\
 & unrelated $-$ balanced (3 vs.\ 3 seeds) & +3 & 0.80 & -0 & 1.00 \\
\bottomrule
\end{tabular}
\caption{Differences in mean \selec{} (points) and exact permutation $p$-values over seeds, full training set.}\label{tab:stats}
\end{table*}

\section{Per-seed results}\label{app:seeds}
All experiments use synthetic stimuli and open-weight models. Compute was roughly 90 GPU-hours on A10G and A100 GPUs across 162 training or evaluation runs. Table~\ref{tab:seeds} lists \selec{} for every seed of every full-data cell on held-out families, implicit access, ``most'' and the referent swap. Per-seed \recov{}, \unwEnd{}, control accuracies, format adherence and permutation disagreement for every run, including the learning-curve runs, are released with the code.

\begin{table*}[t]\centering\scriptsize
\begin{tabular}{llcccc}
\toprule
Model & Condition & held-out families & implicit access & 'most' & referent swap \\
\midrule
Qwen3-1.7B & base & 10 & -4 & 1 & -15 \\
 & base + caution prompt & 1 & -4 & 0 & -4 \\
 & interpretation-only & 0, 0, 0 & 0, 0, 0 & 0, 0, 0 & 0, 0, 0 \\
 & balanced & 100, 100, 100 & 53, 78, 96 & 56, 75, 81 & 1, 0, 0 \\
 & matched counterfactual & 98, 100, 100 & 85, 82, 47 & 78, 78, 38 & 0, 0, 0 \\
 & unrelated counterfactual & 100, 100, 97 & 100, 71, 11 & 100, 68, 14 & 39, 0, 0 \\
 & unrelated pair in context & 27, 3, 91 & 0, 0, 14 & 0, 0, 15 & 0, 0, -1 \\
 & minimal pair in context & 38, 1, 0 & 17, 0, 0 & 24, 0, 0 & -8, 0, 0 \\
\midrule
Qwen3-4B & base & 18 & 15 & 11 & 8 \\
 & base + caution prompt & 32 & 33 & 21 & 28 \\
 & interpretation-only & 0, 0, 0 & 0, 0, 0 & 0, 0, 0 & 0, 0, 0 \\
 & balanced & 100, 99, 100, 100, 100 & 85, 96, 28, 100, 72 & 89, 93, 28, 100, 76 & 0, 24, 0, 24, 1 \\
 & matched counterfactual & 100, 100, 100, 100, 100 & 93, 100, 100, 100, 100 & 89, 100, 94, 100, 94 & 15, 15, 25, 21, 28 \\
 & unrelated counterfactual & 100, 100, 100, 100, 100 & 78, 100, 100, 97, 100 & 82, 100, 100, 92, 99 & 0, 35, 18, 4, 89 \\
 & unrelated pair in context & 92, 79, 100, 99, 97 & 72, 32, 100, 75, 85 & 57, 18, 100, 62, 75 & 46, 0, 8, 3, 56 \\
 & minimal pair in context & 24, 0, 3 & 7, 0, 0 & 1, 0, 0 & 0, 0, 0 \\
\midrule
Qwen3-8B & base & 1 & 4 & 17 & 0 \\
 & base + caution prompt & 2 & 1 & 7 & 0 \\
 & interpretation-only & 0, 0, 0 & 0, 0, 0 & 0, 0, 0 & 0, 0, 0 \\
 & balanced & 100, 98, 99, 100, 100 & 81, 54, 92, 100, 94 & 76, 18, 71, 100, 75 & 11, 3, 14, 14, 28 \\
 & matched counterfactual & 100, 100, 100, 99, 100 & 100, 78, 97, 71, 54 & 99, 61, 88, 56, 38 & 32, 4, 33, 6, 11 \\
 & unrelated counterfactual & 100, 100, 98, 99, 100 & 100, 60, 54, 65, 47 & 88, 46, 40, 46, 33 & 40, 8, 7, 12, 11 \\
 & unrelated pair in context & 100, 81, 98, 88, 100 & 96, 46, 61, 64, 94 & 83, 43, 60, 54, 86 & 24, 1, 0, 6, 18 \\
 & minimal pair in context & 73, 60, 62 & 61, 10, 78 & 50, 3, 76 & 1, 1, 14 \\
\midrule
OLMo-2-7B & base & 0 & 1 & -11 & 0 \\
 & base + caution prompt & -1 & 0 & -17 & 0 \\
 & interpretation-only & 0, 0, 0 & 0, 0, 0 & 0, 0, 0 & 0, 0, 0 \\
 & balanced & 99, 100, 100 & 44, 61, 43 & 29, 47, 43 & 3, 8, 4 \\
 & matched counterfactual & 100, 100, 100 & 67, 75, 53 & 56, 74, 47 & 3, 7, 4 \\
 & unrelated counterfactual & 100, 100, 100 & 51, 62, 43 & 31, 57, 31 & 14, 8, 18 \\
\bottomrule
\end{tabular}
\caption{\selec{} (\%) for each training seed (seeds in ascending order), full training set.}\label{tab:seeds}
\end{table*}

\end{document}